\documentclass[conference]{IEEEtran}
\pdftrailerid{}
\IEEEoverridecommandlockouts
\usepackage{times}

\usepackage[numbers]{natbib}
\usepackage{multicol}
\usepackage[bookmarks=true,hidelinks]{hyperref}

\usepackage{graphicx}
\usepackage{amsmath,amssymb}
\usepackage{booktabs}
\usepackage{array}
\usepackage{tabularx}
\usepackage{multirow}
\usepackage[table]{xcolor}
\usepackage{xspace}
\usepackage{capt-of}
\graphicspath{{figures/}}

\newcommand{\paradigm}{DexFacet\xspace}

\newcommand{\pil}{\pi_{\mathrm{IL}}}

\newcommand{\gapset}{\mathcal G}
\newcommand{\demos}{\mathcal D}

\newcommand{\tabletitle}[1]{%
  \refstepcounter{table}%
  \par\begingroup\noindent\small\raggedright
  \textbf{TABLE~\Roman{table}:}~#1\par\endgroup\vspace{0.6mm}}

\newcommand{\capTeaser}{Real-robot cube brushing with agent-written switching. (a)--(c)~Imitation, RL and agent programs supply different supervision. Hand postures come from separate recordings. (d)~The prism separates capabilities that one task requires together. Reordering the target faces illustrates reuse of the brush stroke.}
\newcommand{\capMethod}{\textbf{DexFacet on barcode scanning.} (a)~Separately scanned texture. (b)~Equal-scale bottles, schematic handoff arcs and measured tilt. The held pose illustrates the rotation target. *Reward from inverse RL. (c)~Handoff by agent-written checks against demonstrated scan starts.}

\hypersetup{pdfcreator={},pdfproducer={},pdfsubject={Robotics},
  pdfkeywords={dexterous manipulation; bimanual imitation; reinforcement learning; in-hand manipulation}}

\begin{document}

\newcommand{\papertitle}{DexFacet: Capability-Factored Learning for Long-Horizon Bimanual Dexterous Manipulation}
\title{\papertitle}
\hypersetup{
  pdftitle={DexFacet: Capability-Factored Learning for Long-Horizon Bimanual Dexterous Manipulation},
  pdfauthor={Zhaoyan Qian, Yanan Zhou, Jinhe Tang, Ruixiao Dai, and Weiming Zhi}
}

\author{%
  \IEEEauthorblockN{Zhaoyan Qian, Yanan Zhou, Jinhe Tang, Ruixiao Dai, Weiming Zhi}
  \IEEEauthorblockA{The University of Sydney\\
  Project website: \href{https://aus.bot/research/dexfacet/}{\textcolor[HTML]{285DAD}{\texttt{https://aus.bot/research/dexfacet/}}}}}

\newsavebox{\dexpatchteaser}
\begin{lrbox}{\dexpatchteaser}
  \begin{minipage}{\textwidth}
    \centering
    \includegraphics[width=\linewidth]{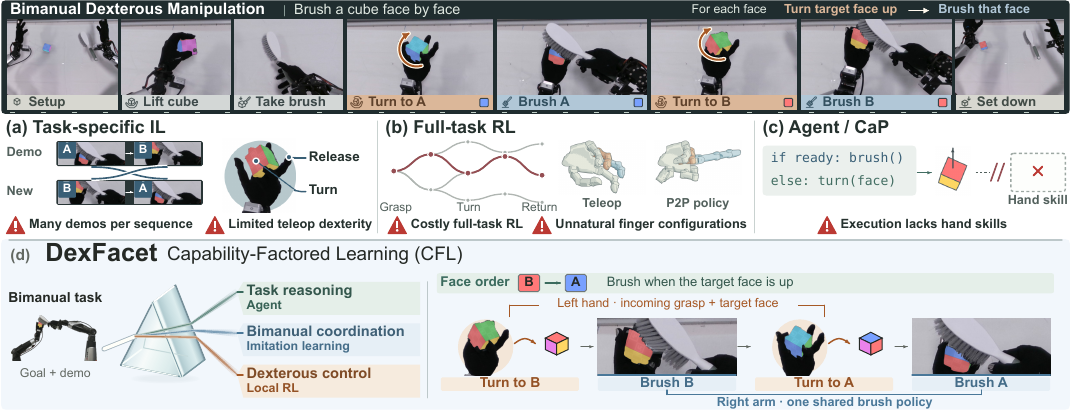}
    \captionof{figure}{\capTeaser}
    \label{fig:teaser}
  \end{minipage}
\end{lrbox}
\IEEEaftertitletext{%
  \vspace{-1.2\baselineskip}
  \noindent\usebox{\dexpatchteaser}\endgraf
  \vspace{4pt}}

\maketitle

\begin{abstract}
Long-horizon bimanual dexterous manipulation requires bimanual coordination of the arms, dexterous control of the fingertips, and task reasoning about task progress. However, a policy learns only what its supervision contains, and each kind of supervision covers only part of these capabilities. Imitation learning reproduces demonstrated coordination but not the in-hand motion that teleoperation fails to show. Reinforcement learning (RL) discovers such motion yet explores a long task poorly. A language-model agent reasons about goals but cannot control the fingers. We hypothesize that assigning each capability to the supervision able to supply it completes tasks that no single kind completes alone. We introduce \paradigm, a capability-factored learning (CFL) paradigm. The agent gives each hand a goal in every stage, imitation learns the demonstrated coordination, and local RL learns the in-hand motion that one hand is missing. On a real robot, \paradigm performs cube brushing, barcode scanning and screwing by alternating imitation and local RL policies.

\end{abstract}

\section{Introduction}
\label{sec:intro}

Long-horizon bimanual dexterous manipulation requires bimanual coordination, dexterous control and task reasoning within a single task. The cube-brushing sequence at the top of Figure~\ref{fig:teaser} shows all three. The right arm brushes a face while the left hand holds the cube steady, which is bimanual coordination. Between strokes the left hand turns the cube in its palm to bring up the next face, which is dexterous control. Deciding which face comes next and when the brush may start is task reasoning. Failure in any one stops the sequence.

However, a policy learns only what its supervision contains, and each kind of supervision covers only part of these capabilities. Imitation learning (IL) in Figure~\ref{fig:teaser}(a) reproduces the arm and hand commands of teleoperated demonstrations~\citep{zhao2023act,chi2023diffusion}. A demonstration contains what the operator can perform through the gloves. The operator sees the cube and cannot feel it, so the demonstrations show the brush stroke and a wrist rotation where the task needs a turn in the palm. A new order of faces also needs new demonstrations. Reinforcement learning (RL) in Figure~\ref{fig:teaser}(b) contains what a reward can score and exploration can reach. It can discover the finger contacts that turn an object in the hand~\citep{openai2020dexterous,qi2022hora,chen2023visual}. Applied to the full task, it must also rediscover the reach, the grasp and the brush stroke that the operator already showed. A language-model agent in Figure~\ref{fig:teaser}(c) contains what language and code can state. It can read the instruction, order the faces and decide when brushing may begin~\citep{liang2022cap}, but its plan needs a hand skill.

We hypothesize that assigning each capability to the supervision able to supply it completes tasks that no single kind completes alone. We introduce \paradigm, the capability-factored learning (CFL) paradigm in Figure~\ref{fig:teaser}(d), where a prism separates one bimanual task into its three capabilities. The agent supplies task reasoning. It divides the task into stages and gives each hand a goal in every stage. IL supplies bimanual coordination and learns the stages that were demonstrated, such as taking the brush and brushing a face. RL supplies dexterous control and learns only the stage that one hand is missing, which we call local RL. On the right, the faces come in a new order. The agent changes the target of the left hand, local RL turns the cube from the grasp it receives, and the right arm reuses one brush policy.

We evaluate \paradigm on a two-arm robot with five-fingered hands. The robot brushes successive cube faces, presents a barcode to a scanner and screws two parts together in the air. The last task exposes a difficulty in combining skills. A successful insertion can leave the part tilted just enough to prevent the fingers from turning it. We therefore evaluate each skill both in isolation and from the states its predecessor delivers.

\noindent Our contributions are as follows.
\begin{itemize}
  \item We formulate capability-factored learning for long-horizon bimanual manipulation, assigning task reasoning to an agent, coordination to IL and dexterous control to local RL.
  \item We use object motion relative to the palm to identify missing turns and use the grasps on either side of a turn to specify where practice starts and when control returns.
  \item We compare glove teleoperation and learned in-hand turns on hardware and trace failures across stage boundaries in three bimanual tasks.
\end{itemize}

\section{Related Work}
\label{sec:related}

\textbf{Imitation of bimanual coordination.}
Wearable and vision-based interfaces map an operator's motion to robot hands~\citep{qin2023anyteleop,cheng2024opentelevision,wang2024dexcap}. Compact policies learn synchronized commands from bimanual demonstrations~\citep{zhao2023act,chi2023diffusion,lin2024hato,zhou2026hantoken}, while larger visuomotor policies train across diverse robot data~\citep{black2025pi05,nvidia2025gr00t}, and DexMimicGen synthesizes new trajectories from a few examples~\citep{jiang2025dexmimicgen}. These approaches supply coordinated arm motion. A demonstration with a fixed grasp gives little supervision for changing the contacts that support the object.

\textbf{Dexterous control from object goals.}
Goal-conditioned RL has transferred in-hand reorientation to physical hands~\citep{openai2020dexterous,qi2022hora,chen2023visual,handa2023dextreme}. It can refine coarse human commands~\citep{yin2025dexteritygen} and coordinate both hands to turn a lid~\citep{lin2024twisting}. Diverse reset states can make longer manipulation sequences accessible to exploration~\citep{yin2026omnireset}. SimDuoReal trains object-conditioned specialists and refines their transitions before distillation~\citep{yan2026simduoreal}. In \paradigm the preceding stage supplies the grasp from which the hand must learn its in-hand turn.

\textbf{Combining supervision across skills.}
Residual RL adapts a base policy~\citep{silver2018residual,ankile2024resip,ankile2025resfit,yuan2024policydecorator}, and LodeStar segments demonstrations before residual refinement~\citep{wan2025lodestar}. NestDex~\citep{zhao2026nestdex} and IMCopilot~\citep{tang2026imcopilot} use learned hand skills as copilots during collection so an outer policy imitates the combined trajectories. Skill chaining trains from or shapes preceding terminal states~\citep{chen2023sequential,lee2021adversarial}. Without a hand copilot, our demonstrations never executed the missing finger motion, so we detect what they lack and assign each capability its supervision.

\section{Capability-Factored Learning for Bimanual Manipulation}
\label{sec:problem}
Our premise is that a policy learns only what its supervision contains. Glove teleoperation returns no contact to the operator, so every demonstration completes the stage by turning the wrist while the object stays fixed in the palm, and more demonstrations repeat this omission. The three capabilities differ in what they need from supervision. Bimanual coordination is motion that the operator can show. Dexterous control is contact that the operator cannot show and a reward can score. Task reasoning is knowledge that neither recorded motion nor a reward holds, such as a new order of faces. Each capability therefore has one supervision able to supply it, and the assignment reduces to finding what the demonstrations lack. Let $\Delta_{h,k}$ be the in-hand rotation that stage $k$ requires of hand $h$, and $r_{h,k}(\tau)$ the object's rotation in the palm during task demonstration $\tau\in\demos$. The uncovered pairs are
\begin{equation}
\gapset=\{(h,k):\Delta_{h,k}>\max\nolimits_{\tau\in\demos} r_{h,k}(\tau)\}.
\label{eq:gap}
\end{equation}
Stages in $\gapset$ go to local RL and the others to imitation, with stages, goals and switching checks supplied by the agent. Eq.~\eqref{eq:gap} tests rotation only. The bottle pickup and the regrasp before insertion also go to local RL, because the demonstrations cover neither the varied placements nor the change of grasp.

Factoring has a cost at the handoffs between stages. Each policy trains from its own starting states, so a sequence completes only if every stage ends in a state from which the next one trained. A local skill must therefore train from the grasps that its predecessor delivers and return control in a grasp that the next stage can use.

\textbf{Hypothesis.} Assigning each capability to the supervision able to supply it should complete long-horizon bimanual dexterous tasks that no single kind completes alone. The hypothesis fails if more demonstrations teach the missing motion, or if the stages in $\gapset$ are not the ones on which an imitation policy alone fails.

\section{\paradigm}
\label{sec:method}
\begin{figure*}[t]
  \centering
  \includegraphics[width=\textwidth]{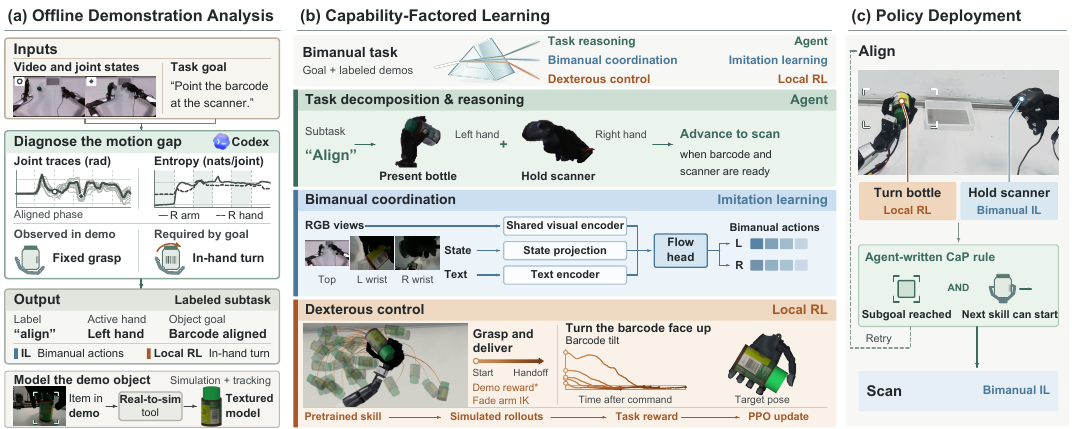}
  \caption{\capMethod}
  \label{fig:method}
\end{figure*}

Figure~\ref{fig:method} follows one segment of barcode scanning. The operator presents a bottle with the left hand and holds the scanner with the right, yet the barcode can still face away. The demonstration tells us where the hands should meet. The instruction tells us which side of the bottle must face the scanner. We use both signals to specify the turn that the operator could not demonstrate.

\subsection{Offline Demonstration Analysis}
\label{sec:locate}
\textbf{Aligning the demonstrations.} We align demonstrations at grasp and release events and resample each interval at a common phase $u$. A grasp may occur earlier in one recording than another. Aligning at the event lets us compare finger configurations as the hand closes, even when the two approaches take different amounts of time.

Figure~\ref{fig:method}(a) marks the scanner grasp and bottle presentation on one joint trace. At each phase we estimate the variance of each joint across demonstrations and average the corresponding Gaussian differential entropies within each arm and each hand. The separate traces let us distinguish a repeatable arm motion from variation in the fingers. Consistency alone cannot identify a missing motion. Holding the same grasp on every attempt also gives low entropy.

\textbf{Labeling a segment.} The agent, Codex, reads the instruction alongside the video and aligned joint traces. It assigns each segment a language label $\ell$, the role of each hand and an object goal. For \emph{align}, the right hand must keep the scanner ready while the left presents the barcode. If the video shows a fixed grasp with the barcode facing away, the agent identifies the left hand as a candidate for local practice.

\textbf{Measuring motion in the palm.} A change in object orientation in the camera image can come entirely from the wrist. We therefore track the object relative to the hand. Given the palm and object poses $T_h^w$ and $T_o^w$ in a common world frame, we compute
\begin{equation}
T_{\rm palm}=(T_h^w)^{-1}T_o^w,\qquad r_{h,k}(\tau)=\int\limits_{T_k(\tau)}\|\boldsymbol\omega^h_t\|\,dt,
\label{eq:palm-pose}
\end{equation}
where $\boldsymbol\omega^h_t$ is the angular velocity of the object relative to the palm during stage $k$ of demonstration $\tau$. If the wrist and bottle rotate together, $T_{\rm palm}$ stays constant. If the fingers roll the bottle across the palm, $T_{\rm palm}$ changes even with a stationary wrist.

Equation~\eqref{eq:gap} flags a missing turn when even the largest accumulated rotation across demonstrations falls short of the required angle. This is a sufficient test for a shortfall in angular travel. A large value of $r_{h,k}$ alone cannot certify that the object turned about the required axis or ended at the target. We use the orientation of the requested face to judge completion.

\textbf{Object geometry.} The mesh in Figure~\ref{fig:method}(a) comes from a separate scan of the demonstrated item. We compile the model with the Artisan SDK~\citep{cai2026artisan} and check its fit on held-out depth views. MuJoCo~\citep{todorov2012mujoco} and FoundationPose~\citep{wen2024foundationpose} use the same object frame. Since the barcode is fixed to the bottle, tracking the bottle gives the direction of the barcode even when a finger covers part of the label.

\subsection{Capability-Factored Learning}
\label{sec:patch}
\textbf{Task reasoning.} The agent uses the stage labels to order the subgoals and specify when each hand can proceed. In Figure~\ref{fig:method}(b), the right hand can approach for scanning only when it holds the scanner and the left hand has exposed the barcode. The required finger motion changes with the way the bottle lands in the palm. The object goal stays the same and serves both as a training target and as a condition for advancing.

\textbf{Bimanual coordination.} A shared visual encoder processes the overhead and wrist views. Joint state and subtask text each have their own encoder. From observation $o_t$ and label $\ell$, a flow head~\citep{chen2026corp} predicts a synchronized chunk of commands for both sides,
\begin{equation}
A_t=\pil(o_t,\ell)=\big[(a^L_{t+r},a^R_{t+r})\big]_{r=0}^{H-1}.
\label{eq:bimanual-chunk}
\end{equation}
The two commands at each offset share an observation and a stage label. During \emph{align}, the recorded right-hand commands still supervise the scanner hold even when the left hand never turns the bottle. This lets a single interval supply a target for imitation on one side and a goal for local RL on the other.

\begin{figure}[t]
  \centering
  \includegraphics[width=\columnwidth]{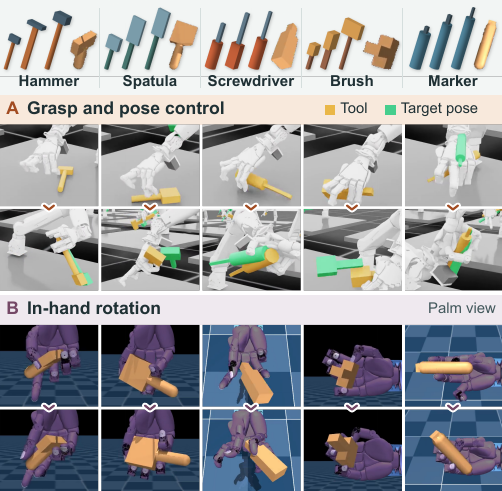}
  \caption{\textbf{Multi-object pretraining in simulation.} Each column follows a tool family. Read each pair from top to bottom. (A)~The hand grasps the tool and the arm moves it toward a target pose (green). (B)~The fingers reorient a tool already in the palm. The two skills use separate rollouts and tool variants.}
  \label{fig:pretraining}
\end{figure}

\textbf{Dexterous control.} We separate the problem of acquiring a grasp from that of changing contacts within it. Figure~\ref{fig:pretraining} illustrates these two forms of practice across tools with different handle lengths, cross sections and head shapes. Following Play2Perfect~\citep{lum2026play2perfect}, we use simulated object goals to train the hand across these variations before specializing the skills to a task.

\textit{Grasp and pose control.} In Figure~\ref{fig:pretraining}(A), the tool starts on the table. The policy must establish a grasp, lift the tool and bring it to the commanded pose. Once the hand holds the tool, inverse kinematics (IK) guides the arm toward the target. The fingers remain under policy control. We reduce the IK weight as the policy reaches more goals, until the policy controls the full motion without assistance.

For scanning, the demonstration supplies a palm-up presentation pose. We retarget the arm reference to the item's starting location and let the policy learn residual commands around that reference. The bottle silhouettes in Figure~\ref{fig:method}(b) depict different starts leading to the same presentation region. The agent specifies the object goal. The inverse RL variant marked in the diagram infers a reward from demonstrated contacts and handoffs. The reported scanning runs use explicit rewards for grasping, retaining and presenting the item.

\textit{In-hand rotation.} Figure~\ref{fig:pretraining}(B) starts with the tool already supported. The spatula blade moves past the fingertips as the handle changes direction in the palm. A rigid grasp would prevent this motion. The policy must release and replace contacts while the remaining fingers support the load.

A bottle delivered to the same workspace location can sit deep in the palm or near the fingertips. To train the turn, we record the end states of successful pickups and sample finger posture $q$ and palm-relative object pose together,
\begin{equation}
z_{\rm turn}^{\rm start}\sim\widehat p_{\rm grasp}^{\rm end},
\qquad z=(q,T_{\rm palm}).
\label{eq:handoff}
\end{equation}
Keeping each pair intact preserves the contact configuration produced by the pickup. Independently sampling its two components could place a finger inside the bottle or leave the bottle unsupported at reset.

We train the scanning skills with PPO~\citep{schulman2017ppo}. For reorientation, the policy reduces $e=\angle(n,n_{\rm goal})$, the angle between the barcode normal and the requested direction, while retaining the bottle. The curriculum increases the range of target rotations. The traces in Figure~\ref{fig:method}(b) show how the angular error evolves after a command to turn the barcode upward.

\begin{figure}[t]
  \centering
  \includegraphics[width=\columnwidth]{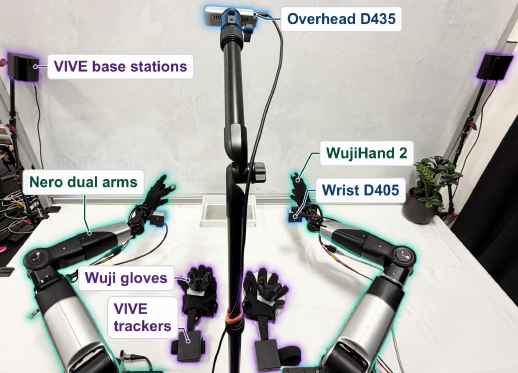}
  \caption{\textbf{Hardware and teleoperation.} Each Nero arm carries a Wuji Hand~2. An overhead camera and two wrist cameras capture the interaction. Gloves and VIVE trackers transmit finger and arm motion.}
  \label{fig:setup}
\end{figure}

\subsection{Policy Deployment}
\label{sec:runtime}
\textbf{Control of the two hands.} Figure~\ref{fig:setup} shows the platform used for collection and deployment. The operator controls both arms and hands through trackers and gloves, with visual feedback and no fingertip force feedback. At deployment, proprioception and the three camera views provide the observations for coordinated action. Object tracking supplies the pose used to evaluate the current subgoal.

In a Code as Policies (CaP) program~\citep{liang2022cap}, the agent specifies which joints a local skill controls and when to hand back control. Under \emph{align} in Figure~\ref{fig:method}(c), local RL turns the bottle with the left fingers while the right hand holds the scanner ready. Selected joints receive $a=(1-\beta)a_{\rm IL}+\beta a_{\rm loc}$, with $\beta$ raised on entry and lowered on return. The remaining joints follow imitation.

\textbf{When to advance.} A cube can reach the requested orientation in a grasp too loose to withstand the brush. We therefore check both the object goal and the grasp returned by the local skill. Let $\mathcal Z_{\rm next}$ contain the starting grasps observed in demonstrations of the next stage. The proposed check is
\begin{equation}
c_t=\mathbf 1\big[e_t\le e_{\max}\big]\;\mathbf 1\Big[\min_{\bar z\in\mathcal Z_{\rm next}}d_w(z_t,\bar z)\le\delta\Big].
\label{eq:exit}
\end{equation}
Here $e_{\max}$ is the goal tolerance. The weighted distance $d_w$ compares finger posture and palm-relative object pose, ignoring rotation about any free axis. We set $\delta$ to the diameter of the demonstrated starts in this metric. This accepts several ways to support the object, although it can reject a usable grasp far from the demonstrations.

The two tests in Figure~\ref{fig:method}(c) must hold together. If the barcode comes into view as the bottle slips toward the fingertips, the rotation policy retains control. Once the grasp and alignment persist, the bimanual policy receives a fresh observation and the label \emph{scan}. This update lets the next action start from the bottle pose actually reached during the turn. A timeout ends the attempt. For scanner pickup on hardware, the program checks grip closure, lift and arm stillness before the left hand starts to pick up the item.

\twocolumn[{%
  \centering
  \includegraphics[width=\textwidth]{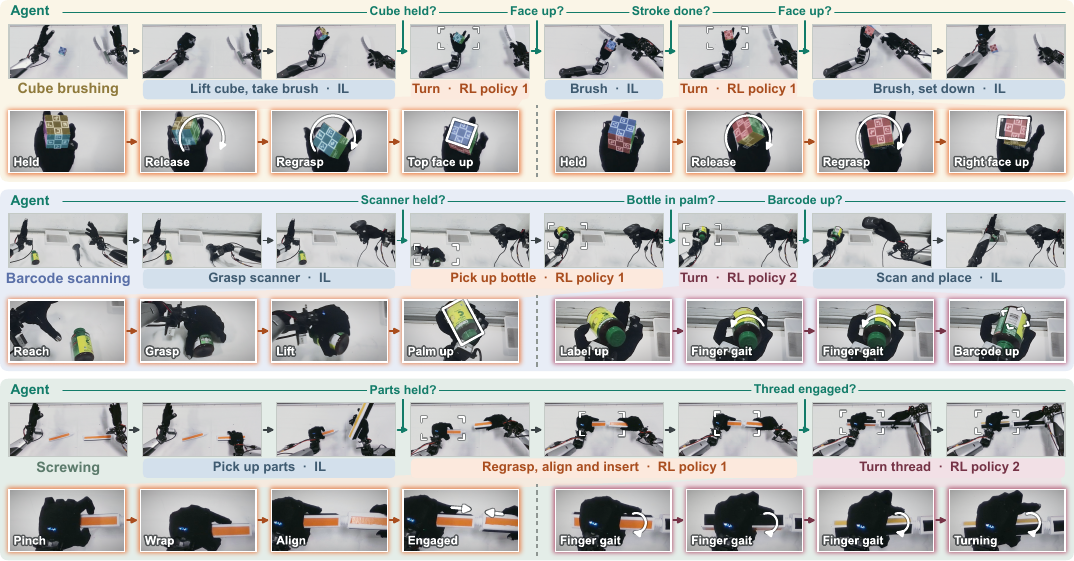}
  \captionof{figure}{\textbf{Three bimanual tasks on hardware.} Close-ups follow the marked hand. Colors denote coordination (blue), local RL (orange and red) and transition checks (green). The cube example combines demonstration replay with live turns. A program controls the final scan and placement. The screwing attempt shown stops before tightening.}
  \label{fig:tasks}
  \vspace{6pt}
}]
\providecommand{\ILc}[1]{\textcolor[HTML]{3F5B71}{#1}}
\providecommand{\RLc}[1]{\textcolor[HTML]{A94D1E}{#1}}
\section{Experiments}
\label{sec:experiments}
The close-ups in Figure~\ref{fig:tasks} follow the fingers as they turn the cube between strokes, expose a barcode while the other hand holds a scanner, and change from a pinch to a wrap before engaging a thread.

\subsection{Can local RL supply the missing turns?}
\label{sec:rq-data}
The operator can demonstrate a brush stroke with a fixed grasp. Turning the cube in the palm requires a finger to release while the others bear the load. The gloves in Figure~\ref{fig:setup} let the operator see the motion but provide no feedback about the load shifting between fingers.

\par\vspace{6pt}\noindent\begin{minipage}{\columnwidth}
  \centering
  \tabletitle{\textbf{In-hand rotation on hardware.} Successful attempts by the operator and by the policies trained in simulation.}
  \label{tab:supervision}
  \footnotesize
  \setlength{\tabcolsep}{3.6pt}
  \begin{tabular*}{\columnwidth}{@{\extracolsep{\fill}}lcc@{}}
    \toprule
    \textbf{Rotation} & Glove teleoperation & \RLc{Local RL} \\
    \midrule
    Turn the barcode up & 1/50 & 42/50 \\
    Turn a cube face & 2/50 & 45/50 \\
    \bottomrule
  \end{tabular*}
\end{minipage}\par\vspace{5pt}

Table~\ref{tab:supervision} compares one operator and the local policies on the same two turns in dedicated hardware trials. The operator rarely completed either turn through the gloves, whereas the policies completed most attempts on both objects. The contrast is specific to the operator and glove interface tested here. It explains the assignment in Figure~\ref{fig:tasks}. The demonstration still teaches the right hand where to hold the scanner even when the left hand needs separate practice to expose the barcode.

\begin{table}[!t]
{\centering
  \tabletitle{\textbf{Hardware outcomes by stage.} Conditional rates use trials that completed the preceding stage. Shaded rows use all starts and end with the full-task result.}
  \label{tab:tasks}
  \footnotesize
  \setlength{\tabcolsep}{1.5pt}
  \renewcommand{\arraystretch}{1.06}
  \begin{tabularx}{\columnwidth}{@{}l*{5}{>{\centering\arraybackslash}X}@{}}
    \toprule
    \textbf{Scanning} & \ILc{Grasp} & \RLc{Pick up} & \RLc{Turn} & \ILc{Scan} & \ILc{Place} \\
    \midrule
    Isolated    & 14/15 & 14/15 & 13/15 & 13/15 & 12/15 \\
    Conditional & -- & 14/17 & 11/14 & 9/11 & 9/9 \\
    \rowcolor[HTML]{EFF2F4}
    From start & 17/20 & 14/20 & 11/20 & 9/20 & \textbf{9/20} \\
    \bottomrule
  \end{tabularx}\par\vspace{2pt}
  \begin{tabularx}{\columnwidth}{@{}l*{4}{>{\centering\arraybackslash}X}@{}}
    \textbf{Cube brushing} & \ILc{Lift} & \RLc{Turn} & \ILc{Brush} & \ILc{Set down} \\
    \midrule
    Isolated    & 19/20 & 17/20 & 16/20 & 19/20 \\
    Conditional & -- & 16/19 & 16/16 & 15/16 \\
    \rowcolor[HTML]{EFF2F4}
    From start & 19/20 & 16/20 & 16/20 & \textbf{15/20} \\
    \bottomrule
  \end{tabularx}\par\vspace{2pt}
  \begin{tabularx}{\columnwidth}{@{}l*{3}{>{\centering\arraybackslash}X}@{}}
    \textbf{Screwing} & \ILc{Pick up} & \RLc{Insert} & \RLc{Turn} \\
    \midrule
    Isolated    & 30/30 & 27/30 & 15/30 \\
    Conditional & -- & 26/30 & 9/26 \\
    \rowcolor[HTML]{EFF2F4}
    From start & 30/30 & 26/30 & \textbf{9/30} \\
    \bottomrule
  \end{tabularx}\par}
\end{table}

\subsection{Do isolated skills compose on hardware?}
\label{sec:rq1}
Table~\ref{tab:tasks} compares stages tested from arranged states with sequences run from the table. After every successful cube turn, the robot also completed the brush stroke. In screwing, most trials reached thread engagement, yet most of those failed during tightening. The isolated and conditional rows pinpoint the largest loss at the transition from insertion to turning.

\par\smallskip\noindent\begin{minipage}{\columnwidth}
  \centering
  \includegraphics[width=\columnwidth]{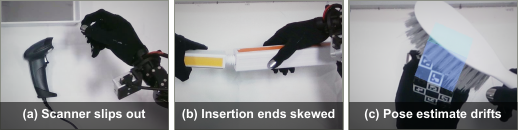}
  \captionof{figure}{\textbf{Hardware failures.} (a)~The scanner slips. (b)~The parts engage at an angle. (c)~The estimated cube pose drifts under occlusion.}
  \label{fig:failures}
\end{minipage}\par\vspace{4pt}

\begin{figure*}[t]
  \centering
  \includegraphics[width=\textwidth]{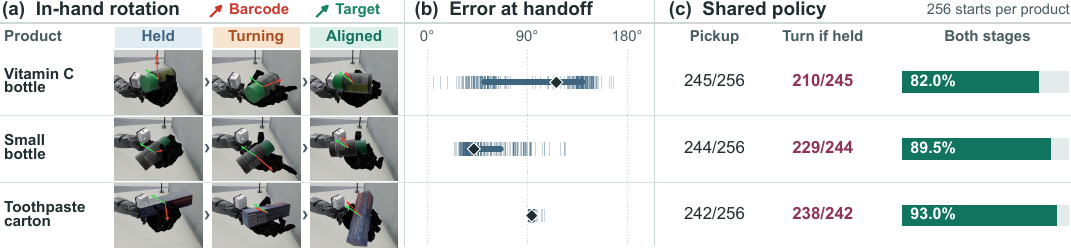}
  \caption{\textbf{In-hand rotation.} (a)~Illustrative Filament replays with product-specific policies. (b,c)~Independent evaluation of a shared rotation policy. Ticks show barcode errors at pickup, diamonds medians and bars interquartile ranges. Alignment tolerance is $15^\circ$.}
  \label{fig:policy-handoff}
\end{figure*}

\begin{figure*}[t]
  \centering
  \includegraphics[width=\textwidth]{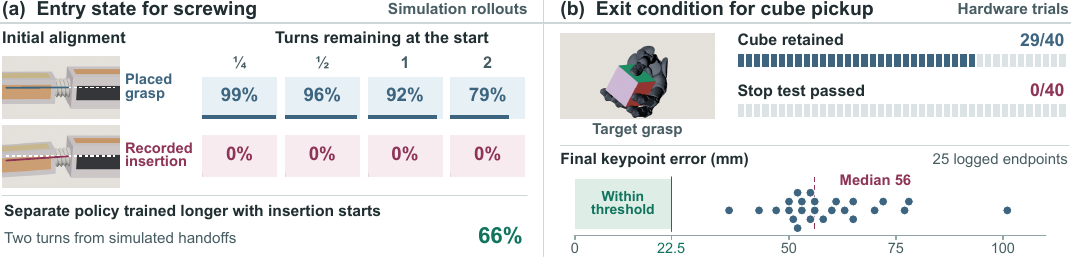}
  \caption{\textbf{Entry and exit conditions.} (a)~Schematic renders show the screw axis (solid) and socket axis (dashed) beside completion rates in simulated training rollouts. (b)~The render shows the target grasp. The keypoint error limit is 22.5\,mm. Of 29 trials retaining the cube, 25 logged a final error and four triggered protection.}
  \label{fig:handoff-evidence}
\end{figure*}

In Figure~\ref{fig:failures}, slippage and tilt change the state the next controller receives. Occlusion can trigger a switch on an incorrect pose estimate.

\subsection{How does the received grasp affect the next skill?}
\label{sec:multi-object}
\textbf{Pickup and rotation.} In simulation, each product's pickup policy passed its final grasp directly to a shared rotation policy that could also adjust the arm. The small-bottle approach accounted for the barcode direction, and the carton started flat.

Figure~\ref{fig:policy-handoff}(a) illustrates how the barcode turns toward the scanner. In the shared-policy tests in Figure~\ref{fig:policy-handoff}(b), the carton consistently required about a quarter turn. The vitamin~C bottle settled over a wider range of orientations. Some grasps left the barcode facing the palm, while others already placed it close to the target.

The product ranking reverses in Figure~\ref{fig:policy-handoff}(c). The vitamin~C bottle had the most successful pickups and the fewest completed turns. The carton showed the opposite pattern. Pickup success alone thus gives little indication of the difficulty of the next turn. Shape and approach also vary across products, so the comparison cannot isolate the effect of orientation.

\textbf{Entry into a turn.} Skill chaining requires compatible terminal and initial states~\citep{chen2024scar,jung2025spin}. The screwing test in Figure~\ref{fig:handoff-evidence}(a) holds the policy fixed while changing how the parts enter the turn. The policy trained mostly from grasps placed on the thread. It usually finished even when two turns remained. From recorded insertions it failed even when only a quarter turn remained.

An insertion can leave the wrist flexed and the part tilted, even at a similar depth in the hand. Shortening the remaining rotation leaves this initial contact unchanged. A policy trained with recorded insertions often finished from simulated handoffs, although its longer training run prevents isolating the effect of start selection.

\textbf{Returning control.} Figure~\ref{fig:handoff-evidence}(b) tests a separate RL cube pickup on hardware. The hand often retained the cube, yet the stop condition never fired. We measured the largest displacement of the cube's keypoints from the demonstrated pose, allowing for cube symmetries. Every logged endpoint lay outside the pose tolerance. A switch tied to this single reference would therefore keep waiting even with the cube in hand.

This motivates the set of demonstrated starts in Eq.~\eqref{eq:exit}. For brushing, the relevant property of a grasp is whether the exposed face can withstand a stroke. The sequence trials in Table~\ref{tab:tasks} use a different lift controller and do not isolate the effect of the stopping rule.

\section{Conclusion}
\label{sec:conclusion}
\begingroup
\setlength{\parfillskip}{0pt}
A demonstration can teach two hands to work together even when it omits the finger motion the task requires. \paradigm uses an agent to specify object goals, imitation to learn bimanual coordination and local RL to practice the missing turns. On hardware, these policies repeatedly exposed the barcode and turned the cube in the palm, motions the operator rarely achieved through gloves. Every successful cube turn left the hand ready for the next brush stroke. In screwing, a tilted insertion could prevent the fingers from advancing the part. These outcomes show why a local skill must accept the grasp it receives and leave the object ready for the next action.
\par\endgroup

\onecolumn
{\fontsize{9.5pt}{11.5pt}\selectfont
\setlength{\bibsep}{3.2pt plus 0.4pt minus 0.3pt}
\begin{multicols}{2}
\bibliographystyle{unsrtnat}
\bibliography{refs}
\end{multicols}
}

\end{document}